\documentclass[letterpaper]{article} % DO NOT CHANGE THIS
\usepackage[preprint]{aaai2027}  % DO NOT CHANGE THIS
\usepackage[hyphens]{url}  % DO NOT CHANGE THIS
\usepackage{graphicx} % DO NOT CHANGE THIS
\usepackage{natbib}  % DO NOT CHANGE THIS AND DO NOT ADD ANY OPTIONS TO IT
\usepackage{caption} % DO NOT CHANGE THIS AND DO NOT ADD ANY OPTIONS TO IT
\usepackage{booktabs}
\usepackage{adjustbox}
\usepackage{amsmath, amsfonts, amssymb}
\usepackage{multirow}

\title{Localizing Hallucinations: Weakly Supervised Spatio-Temporal\\ Uncertainty Quantification in LLM Activations}
\author{Javier Quiros, Fatemeh Haji, and Peyman Najafirad}
\affiliations{Secure AI and Autonomy Lab\\
The University of Texas at San Antonio\\
\{javier.delarosaquiros, fatemeh.haji, peyman.najafirad\}@utsa.edu}

\begin{document}
\maketitle

\begin{abstract}
Hallucinations in Large Language Models (LLMs) pose reliability risks in long-form generations where supported and unsupported claims can appear in the same response. Existing internal-representation detectors often probe fixed layer-token positions, compress token activations, or classify claims in isolation, missing signals distributed across tokens and layers. We introduce Spatio-Temporal Transformer (ST2), a two-stage detector that scores generated tokens from short- and long-term memory over hidden-state activations. Across long-form biographical generation, open-ended factual QA, and retrieval-augmented QA, ST2 improves over the strongest confidence baseline by $44.8\%$ in aggregate, ranks first or second in all nine dataset--model settings, and remains $13.7\%$ above the strongest confidence baseline under weaker sequence-level supervision.
\end{abstract}

\section{Introduction}

Recent progress in large language models has demonstrated impressive capabilities in generating long-form answers across retrieval-augmented generation, biographies, and explanatory tasks.
However, their growing use also raises concerns about reliability, because fluent outputs can contain localized factual errors that are difficult to notice. A useful hallucination detector should identify where unreliable content appears, not just whether the full response is hallucinated. This distinction matters for retrieval-augmented answers, biographies, and long explanations, where a single unsupported span can be hidden inside otherwise correct text
\citep{niu2024ragtruth,min2023,wei2024}.

\begin{figure}[t]
\centering
\includegraphics[width=0.78\linewidth]{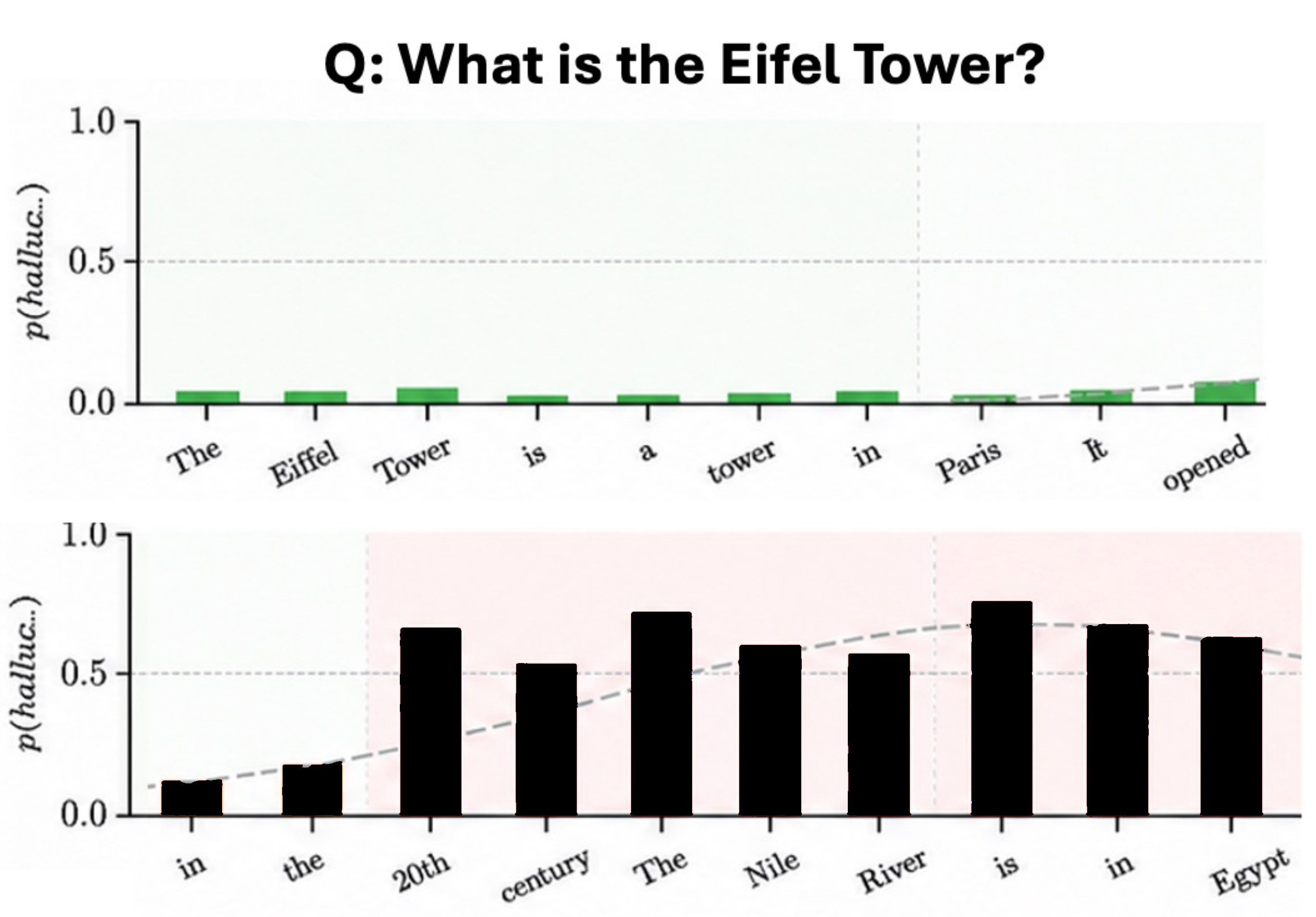}
\caption{\textbf{Hallucination evidence can precede unsupported tokens.}
ST2 uses trailing activation windows to capture signals before the
unsupported continuation.}\label{fig:st2_example}
\end{figure}

Confidence-based methods estimate uncertainty from sequence probabilities,
entropy, or related token statistics, but they do not directly model semantic
equivalence and often degrade on long-form generations
\citep{malinin2021uncertainty,duan2024shifting,schweighofer2025rethinking}.
Sampling-based methods compare several generations, and verifier pipelines
decompose responses into claims and check them with external systems
\citep{kuhn2023semantic,lin2024generating,jiang2024,manakul2023,min2023,zhao2024}.
These methods can be accurate, but repeated sampling, retrieval, or LLM-based
judging is expensive when applied across long passages. Mechanistic methods avoid
extra LLM calls by inspecting hidden states of the generating model
\citep{azaria2023,marks2023,liu2024,ji2024}, but each family captures only
part of the hidden-state signal. Fixed layer-token probes are cheap but miss uncertainty signals that move
across layers, positions, models, and tasks \citep{kadavath2022,orgad2024}.
Probes that analyze activations across tokens capture more distributed signal, but pooling
long token sequences into a fixed dimension can discard token-local evidence as
outputs grow longer \citep{barshalom2025}. The common workaround is to extract claims, classify each
claim, and broadcast the verdict to the claim's text span, but this ignores useful signals before the span.
\citep{snyder2024,he2024}.

We recast per-token hallucination detection based on internal representations as a weakly supervised temporal
localization approach similar to weakly-supervised temporal action localization, where a model localizes action frames from video labels without per-frame supervision
\citep{pilhyeonlee2021}. We treat hidden-state activations as a temporal sequence
over the token axis. Each instance is a window of the activations from all layers across a fixed token length.
Figure~\ref{fig:st2_example} shows the motivation for this
windowed view: uncertainty signals can appear before unsupported tokens and
continue through the hallucinated span. Based on this representation, we build
Spatio-Temporal Transformer (ST2): a per-token hallucination detector with
short-term memory from a vision encoder over layer-token windows and
long-term memory from a temporal head that summarizes signals from previous
tokens. Concretely, we contribute:
\begin{enumerate}
    \item We formulate mechanistic hallucination detection as weakly supervised
    temporal localization over hidden-state activation windows, enabling token
    scores to be trained and evaluated against claim-derived span labels.

    \item We propose ST2, a per-token hallucination detection model that encodes windows of
    activations across layers and tokens with a Vision Transformer encoder and propagates relevant signals with
    a Mamba-2 temporal head. We train ST2 with a two-stage framework. The first stage uses MIL on isolated span of claims. The second stage refines token localization on full responses using a token mask derived from the claim spans.

    \item We demonstrate granular long-form uncertainty localization on
    biographical generation, open-ended factual QA, and retrieval-augmented QA
    when training with claim-level labels: ST2 improves over the
    strongest confidence baseline by $44.8\%$ in aggregate, ranks first or
    second in all nine (dataset, model) settings, and attains the lowest
    aggregate calibration error.
    A sequence-level ST2 variant evaluated on short-form and long-form QA,
    machine translation, and math remains $13.7\%$ above the
    strongest confidence baseline on average under weaker sequence-level
    supervision.
\end{enumerate}

\section{Related Work}
\label{sec:related_work}

\subsection{Uncertainty quantification}

Confidence-based methods derive uncertainty from the predictive
distribution of a single generation, including sequence probability, token
entropy, negative log-likelihood, or relevance-weighted variants
\citep{malinin2021uncertainty,duan2024shifting,schweighofer2025rethinking}.
Multi-generation methods instead measure semantic agreement,
self-consistency, or graph-based similarity among sampled answers
\citep{kuhn2023semantic,lin2024generating,jiang2024,manakul2023,band2024}.
Both families operate on final outputs. The latter further requires
repeated sampling, external entailment models, or LLM-based judging.

\subsection{Fixed-position probes}

Probing methods train classifiers on internal representations from
predetermined layers or token positions
\citep{kadavath2022,snyder2024,zou2023,li2024}.
FactCheckMate \citep{alnuhait2025factcheckmate} probes input hidden
states to anticipate errors before generation, though only on
short-form QA. These detectors rely on fixed layer-token slices,
missing signals whose location shifts across
models, tasks, or responses.

\subsection{Adaptive-position probes}

Some approaches focus on scoring atomic claims \citep{snyder2024,he2024},
while others directly detect hallucinated tokens.  \citep{he2024,su2024}.
Claim-level probes require pipelines to extract claims while isolated token scoring can miss signals in previous tokens. Other methods analyze the hidden-states across tokens such as ACT-ViT \citep{barshalom2025actvit}
which processes activations from all layers and tokens as an image, yet it is ill-suited for long-form responses, since compressing the activation image to a fixed size discards token-local evidence as outputs grow longer.
HaMI \citep{niu2025hami} uses multi-instance learning to flag tokens with
hallucination signals, but its objective does not directly discriminate
hallucinated tokens from correct ones within a response.
Additionally, HaMI only analyzes the hidden-states activations from one layer whereas our method captures activations from all layers and previous tokens. Unlike prior
mechanistic detectors, which either pool the full response, probe
fixed positions, or classify claims in isolation, ST2 jointly models
spatial and temporal structure of activations to
produce per-token scores for long-form responses.

\section{Problem Definition}
\label{sec:notation}

Given a sequence of input tokens
$\mathbf{X} = \{x_1, x_2, \ldots, x_m\}$ consisting of a prompt, an
LLM generates a response
$\mathbf{Y} = \{y_1, y_2, \ldots, y_T\}$ of length $T$. Under greedy decoding, each token
$y_i$ is selected from the next-token distribution over the
vocabulary $\mathcal{V}$ as
$y_i = \arg\max_{v \in \mathcal{V}} P(v \mid y_{<i}, \mathbf{X})$. By accessing the
internal states of the model, we extract the hidden representation
$\mathbf{h}_{i,l} \in \mathbb{R}^{D}$ at layer $l$ for each
generated token $y_i$, where $D$ is the hidden dimension of the LLM.
Stacking representations across all $L$ layers and $T$ generated
tokens yields the hidden-state activation tensor
$A \in \mathbb{R}^{L \times T \times D}$.

Given a dataset
$\mathcal{D} = \{(\mathbf{X}_n, \mathbf{Y}_n, c_n)\}_{n=1}^{N}$,
where $\mathbf{X}_n$ are prompts, $\mathbf{Y}_n$ are generated
responses, and $c_n \in \{0,1\}$ are sequence-level correctness
labels ($c_n = 1$ if the response is correct and $c_n = 0$ if hallucinated), each response is accompanied by its activation tensor $A_n$.
In long-form corpora, each response additionally carries claim-level
annotations
$\{(\ell_m, r_m, \tilde{y}_m)\}_{m=1}^{M}$ for its $M$ claims, where $\ell_m$ and $r_m$ are the start and end
token positions of claim $m$ and $\tilde{y}_m \in \{0,1\}$ is its
support label ($\tilde{y}_m = 1$ if the claim is supported and $\tilde{y}_m = 0$ if hallucinated).

\section{Method}
\label{sec:model}

\begin{figure*}[!t]
\centering
\includegraphics[width=\linewidth]{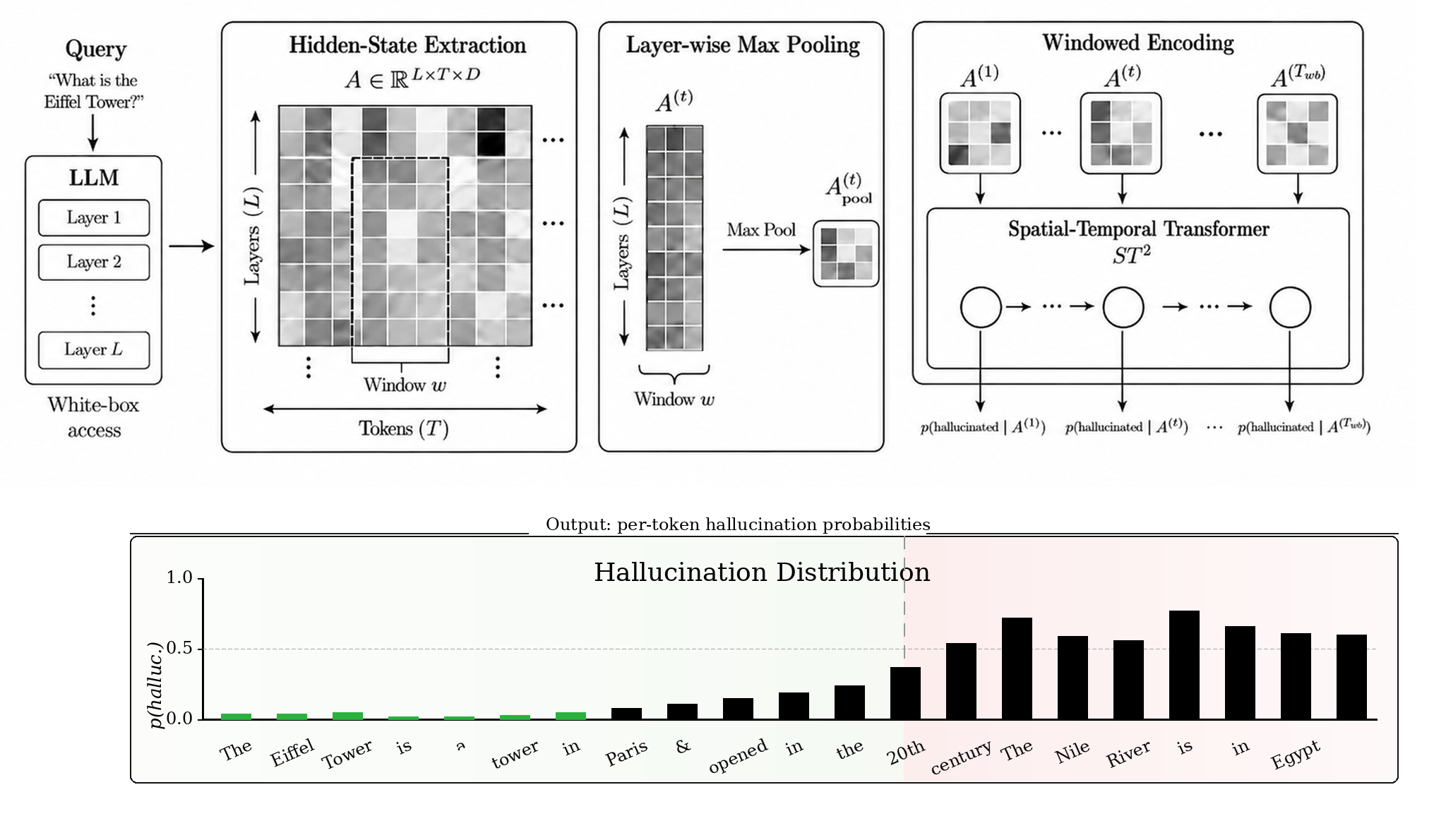}
\caption{\textbf{ST2 estimates hallucination risk from activation windows.}
The model converts white-box response activations into temporally smoothed
token scores, so evidence before an unsupported span can contribute to
the final localization.}
\label{fig:overview}
\end{figure*}

ST2 aims to localize hallucination signals in long-form LLM generations based on short-term and long-term context from hidden-state activations. We formulate this as weakly supervised temporal localization over activation windows across tokens. ST2 uses a Vision Transformer to capture short-term context by encoding a window of activations from all layers of tokens within it. The long-term context is captured by a Mamba-2 temporal head that propagates a state of previous signals across the generated sequence.
This framework is presented in Figure~\ref{fig:overview}. Below we introduce each component in
detail.

\subsection{Input Preprocessing}
\label{sec:preprocessing}

For each generated position $t$, let $A^{(t)} \in \mathbb{R}^{L \times D}$
denote the hidden-state activations of token $t$ across all $L$ layers.
We form the windowed activations
\begin{equation}
\tilde{A}^{(t)} = \bigl[\, A^{(t-W+1)},\, \ldots,\, A^{(t-1)},\, A^{(t)} \,\bigr]
\in \mathbb{R}^{L \times W \times D},
\end{equation}
stacking the current token with its $W{-}1$ predecessors along the
token axis. A layer-wise max pool reduces the $L$ layer dimension of
$\tilde{A}^{(t)}$ to a target size $L_p$ while preserving the window
width, and a learned linear projection then reduces the channel
dimension from $D$ to $D_p$, yielding the encoder input
$\tilde{A}_{\mathrm{pre}}^{(t)} \in \mathbb{R}^{L_p \times W \times D_p}$.

\subsection{Encoder}
\label{sec:encoder}

Each preprocessed window $\tilde{A}_{\mathrm{pre}}^{(t)}$ is treated as an
$L_p \times W$ activation image with $D_p$ channels and encoded by a Vision
Transformer \citep{dosovitskiy2021image} into a dense
embedding $e^{(t)} \in \mathbb{R}^{d}$ per window. Stacking the
$T$ window embeddings yields $E \in \mathbb{R}^{T \times d}$.

\subsection{Temporal Head}
\label{sec:temporal_head}

A
residual stack of Mamba-2 blocks \citep{albertgu2024} processes $E$
along the token axis, propagating long-range temporal context into
each position. A linear head then maps each contextualized embedding
to a scalar logit:
\begin{equation}
\hat{z}^{(t)} = h\bigl(\mathrm{Mamba\text{-}2}(E)_t\bigr),
\end{equation}
and the per-window hallucination probability is obtained via the
sigmoid function:
\begin{equation}
p(\mathrm{hallucinated} \mid \tilde{A}^{(t)}) = \sigma(\hat{z}^{(t)}).
\label{eq:p_hal}
\end{equation}
Mamba-2's linear-time selective state-space recurrence makes the
temporal head architecturally compatible with long sequences,
where each new token only requires a constant-memory state update.
This state summarizes signals from previous tokens. The complete
sequence $\{p(\mathrm{hallucinated} \mid \tilde{A}^{(t)})\}_{t=1}^{T}$ gives
the per-token hallucination probabilities shown at the bottom of
Figure~\ref{fig:overview}.

\subsection{Two-Stage Training}
\label{sec:stage2}

Training proceeds in two stages. Stage~1 trains the detector on claim-level labels using MIL.
The objective of Stage~2 is discriminating hallucinated from correct tokens.

\paragraph{Stage~1: MIL training on claims.}
Stage~1 trains the detector with a multi-instance learning (MIL) objective so that tokens in hallucinated claim spans receive higher hallucination logits than tokens in supported claim spans. For claim $m$, let $\mathcal{I}_m=\{t:\ell_m \leq t \leq r_m\}$ be the token indices covered by its span and let $b_m=1-\tilde{y}_m$ be the
hallucination target induced by the claim verifier. The detector produces per-token logits $\hat{z}^{(t)}$ and aggregates them to obtain logits scoring the hallucination likelihood of each claim span by averaging their top-$k_m$ logits, following the adaptive top-$k$ strategy from \citep{niu2025hami}:
\begin{equation}
\begin{aligned}
\hat{z}_m &=
\tfrac{1}{k_m}
\sum_{t \in \mathrm{Top}_{k_m}(\mathcal{I}_m)}
\hat{z}^{(t)}, \\
\hat{p}_m &= \sigma(\hat{z}_m),
\end{aligned}
\end{equation}
The Stage-1 objective is the average binary cross-entropy over claims:
\begin{equation}
\mathcal{L}_{1} = \frac{1}{M}\sum_{m=1}^{M} \mathrm{BCE}(\hat{p}_m, b_m).
\end{equation}
Building on the MIL framework of \citet{ilse2018}, this top-$k$ objective selects different
training windows depending on the claim label. For hallucinated claims,
it concentrates supervision on the windows with the strongest
hallucination signals. For supported claims, the selected high-logit
windows are hard negatives: correct-span windows that the current
detector is most likely to misclassify as hallucinated.

\paragraph{Stage~2: token discrimination refinement.}
Stage~2 trains the detector for per-token hallucination prediction over full responses. It is initialized from the Stage-1 checkpoint: the encoder is fine-tuned and the temporal head is fully trained, with the Stage-1 MIL loss dropped. Supervision comes from the label token mask $\mu_t \in \{0,1\}$, which marks tokens covered by the claim spans $\{(\ell_m, r_m)\}_{m=1}^{M}$ after assigning overlapping tokens to a single claim span. Each masked token $t$ carries the hallucination target $b_t = 1 - \tilde{y}_{m(t)} \in \{0,1\}$, where $m(t)$ is the resolved claim whose span contains $t$. The Stage-2 objective is a masked per-token binary cross-entropy averaged over the covered tokens:
\begin{equation}
\mathcal{L}_{2} = \frac{1}{\sum_{t=1}^{T} \mu_t}\sum_{t=1}^{T} \mu_t \, \mathrm{BCE}\bigl(\sigma(\hat{z}^{(t)}), b_t\bigr).
\end{equation}
This objective extends supervision from isolated claim spans to all covered tokens across the response, allowing the Mamba-2 recurrence to propagate signal across span boundaries.
\section{Experimental Setup}
\label{sec:experiments}

\begin{table*}[!t]
\centering
\setlength{\tabcolsep}{2.5pt}
\renewcommand{\arraystretch}{1.05}
\scriptsize
\adjustbox{max width=\textwidth}{%
\begin{tabular}{l ccc ccc ccc}
\toprule
 & \multicolumn{3}{c}{RAGTruth} & \multicolumn{3}{c}{FactScore} & \multicolumn{3}{c}{LongFact} \\
\cmidrule(lr){2-4} \cmidrule(lr){5-7} \cmidrule(lr){8-10}
Method & Mistral-7B & Llama-2-13B & Llama-2-70B & Mistral-7B & Llama-2-13B & Llama-2-70B & Mistral-7B & Llama-2-13B & Llama-2-70B \\
\midrule
\multicolumn{10}{l}{\textit{Confidence}} \\
\cmidrule(l){1-10}
MaximumSequenceProbability       & 0.572 & 0.536 & 0.545 & 0.524 & 0.511 & 0.516 & 0.518 & 0.512 & 0.517 \\
Perplexity                       & 0.572 & 0.536 & 0.545 & 0.524 & 0.511 & 0.516 & 0.518 & 0.512 & 0.517 \\
MeanTokenEntropy                 & 0.573 & 0.542 & 0.549 & 0.525 & 0.511 & 0.516 & 0.520 & 0.513 & 0.518 \\
SelfCertainty                    & 0.423 & 0.442 & 0.435 & 0.482 & 0.500 & 0.497 & 0.490 & 0.489 & 0.483 \\
TokenSAR                         & 0.569 & 0.531 & 0.540 & 0.524 & 0.512 & 0.517 & 0.506 & 0.512 & 0.517 \\
MeanPointwiseMutualInformation   & 0.600 & 0.593 & 0.607 & 0.500 & 0.507 & 0.524 & 0.532 & 0.525 & 0.521 \\
BoostedProbSequence              & 0.571 & 0.536 & 0.544 & 0.524 & 0.511 & 0.516 & 0.518 & 0.512 & 0.517 \\
CSL                              & 0.567 & 0.530 & 0.538 & 0.523 & 0.511 & 0.510 & 0.501 & 0.510 & 0.512 \\
AttentionScore                   & 0.479 & 0.508 & 0.508 & 0.491 & 0.496 & 0.507 & 0.524 & 0.510 & 0.509 \\
RAUQ                             & 0.578 & 0.541 & 0.542 & 0.524 & 0.513 & 0.520 & 0.522 & 0.515 & 0.521 \\
\midrule
\multicolumn{10}{l}{\textit{Mechanistic}} \\
\cmidrule(l){1-10}
FactProbe                        & 0.863 & 0.861 & \underline{0.836} & 0.468 & \underline{0.861} & \textbf{0.877} & 0.636 & \textbf{0.702} & \textbf{0.730} \\
HaMI                             & \underline{0.868} & \underline{0.873} & 0.733 & 0.545 & 0.705 & 0.726 & 0.627 & 0.666 & 0.681 \\
Act-ViT (F-v2, N\textsubscript{eff}=6)
	                                 & 0.570 & 0.615 & 0.713 & \textbf{0.676} & 0.748 & 0.719 & \underline{0.638} & 0.624 & 0.600 \\
\midrule
\multicolumn{10}{l}{\textit{Ours}} \\
\cmidrule(l){1-10}
ST2                              & \textbf{0.921} & \textbf{0.899} & \textbf{0.896} & \underline{0.571} & \textbf{0.916} & \underline{0.816} & \textbf{0.681} & \underline{0.686} & \underline{0.721} \\
\bottomrule
\end{tabular}%
}
\caption{\textbf{Primary long-form localization comparison.}
AUROC is reported for each method; the best score per
column is in \textbf{bold}, the second best is \underline{underlined}.}
\label{tab:token_level}
\end{table*}

\paragraph{Datasets.}
\label{sec:datasets}
We evaluate ST2 on six benchmarks. For long-form token-level
localization we use RAGTruth \citep{niu2024ragtruth}, a
retrieval-augmented generation corpus with token-level human
annotations across QA, summarization, and data-to-text prompts;
FactScore \citep{min2023}, biography prompts whose atomic claims are
verified against Wikipedia; and LongFact \citep{wei2024}, open-ended
prompts paired with the SAFE verification pipeline. For RAGTruth, we
extract activations via teacher-forced forward passes over the
annotated responses to preserve alignment with the human span
annotations. For sequence-level detection we use TriviaQA
(short- and long-form QA), WMT19 De-En (machine translation), and
GSM8K (chain-of-thought math) from the LM-Polygraph benchmark
\citep{fadeeva2023lmpolygraph,vashurin2025lmpolygraph}, scored with
AlignScore (TriviaQA, GSM8K) and COMET (WMT19 De-En).

\paragraph{Models.}
We use three instruction-tuned open-weight LLMs:
Mistral-7B-Instruct \citep{albertqjiang2023}, Llama-2-13B-chat
\citep{touvron2023}, and Llama-2-70B-chat \citep{touvron2023}.

\paragraph{Compute.}
Detector training takes 5.8--13.4 hours per dataset on a single NVIDIA
H200 GPU; the base LLMs are frozen and used only to generate responses
and provide hidden-state activations.

\paragraph{Baselines.}
\label{sec:baselines}
We compare ST2 with a broad set of recent
methods, covering both confidence-based and internal representation
approaches. The confidence-based methods score uncertainty from
the model's next-token distribution over generated tokens:
Maximum Sequence Probability (the LM-Polygraph default),
Perplexity \citep{fomicheva2020unsupervised},
Mean Token Entropy \citep{fomicheva2020unsupervised},
Self-Certainty \citep{kang2025selfcertainty},
TokenSAR \citep{duan2023},
Mean Pointwise Mutual Information \citep{takayama2019pmi},
BoostedProbSequence \citep{dinh2025boostedprob},
Contextualized Sequence Likelihood \citep{lin2024csl},
Attention Score \citep{sriramanan2024attention}, and
RAUQ \citep{vazhentsev2025rauq}. For internal representation methods, we include
Fact-Probe \citep{han2025factprobe}, a method that extracts claims and classifies them with a linear probe,
HaMI \citep{niu2025hami}, a non-linear probe trained using MIL with adaptive top-k token selection,
and Act-ViT \citep{barshalom2025actvit}, which encodes pooled activations
from the current and previous tokens. ST2 is our model trained on the
two-stage pipeline (Section~\ref{sec:stage2}). We exclude sampling-based detectors
because our comparison targets methods that operate within one
generation and can be evaluated from the generated response and its
associated model internals.

\paragraph{Evaluation.}
\label{sec:evaluation}
Similar to \citet{fadeeva2023lmpolygraph}, we evaluate hallucination
detection by computing the area under the receiver operating
characteristic curve (AUROC) as the primary discrimination metric.
For calibration, we report expected calibration error (ECE), where
lower values indicate better calibrated uncertainty scores.

\section{Results and Analysis}
\label{sec:results}

\subsection{Hallucination detection on long-form generations}
\label{sec:results_long_form}

We evaluate long-form hallucination localization at the token level in
Table~\ref{tab:token_level}. Across the nine evaluation settings (three long-form datasets $\times$ three LLMs),
ST2 improves over the strongest confidence baseline by $44.8\%$ in aggregate, with per-setting gains
from $8.8\%$ to $78.6\%$; it ranks first in five settings and second in the remaining four. Against internal representation baselines, ST2 gains an average of $12.2\%$.
It outperforms HaMI across the three datasets by $5.8\%$--$16.6\%$ on average. It also exceeds Act-ViT
by $6.7\%$--$61.6\%$ in the other eight settings, underperforming only on the Mistral outputs from FactScore by $15.5\%$. Despite FactProbe requiring the extraction of claims,
ST2 surpasses it by $4.4\%$--$22.0\%$ in 6 of the 9 settings.

These results show that ST2 is effective at predicting token hallucinations
across diverse long-form settings; the contribution of its temporal head
is isolated in the ablation below. The strongest ST2 performance is on
RAGTruth, which also has the largest training set. Aggregated
sentence- and claim-level evaluations reduce sensitivity to token noise
and better match the factuality annotation unit.

\subsection{Sequence-level hallucination detection}
\label{sec:results_polygraph}

The sequence-level benchmark compares ST2 with other methods
using labels for the entire sequence instead of individual claims.
Under this weaker supervision, ST2 is still $13.7\%$ better than the strongest confidence
baseline on average and improves over individual confidence baselines in
$28$ of $30$ comparisons. It remains competitive with the internal representation
probes, underperforming them by only about $1.79\%$ on average.

\subsection{Cross-dataset generalization}
\label{sec:results_cross_dataset}

We next compare how detectors trained on one long-form
dataset transfer to the other two.

% Removed from the main text: the relative AUROC-drop view penalizes
% methods with the strongest in-domain performance, and its numbers are
% pending re-verification (author note, 2026-07-28).
% \input{figs/fig_cross_dataset_auroc}

\begin{figure}[!b]
\centering
\includegraphics[width=0.96\linewidth]{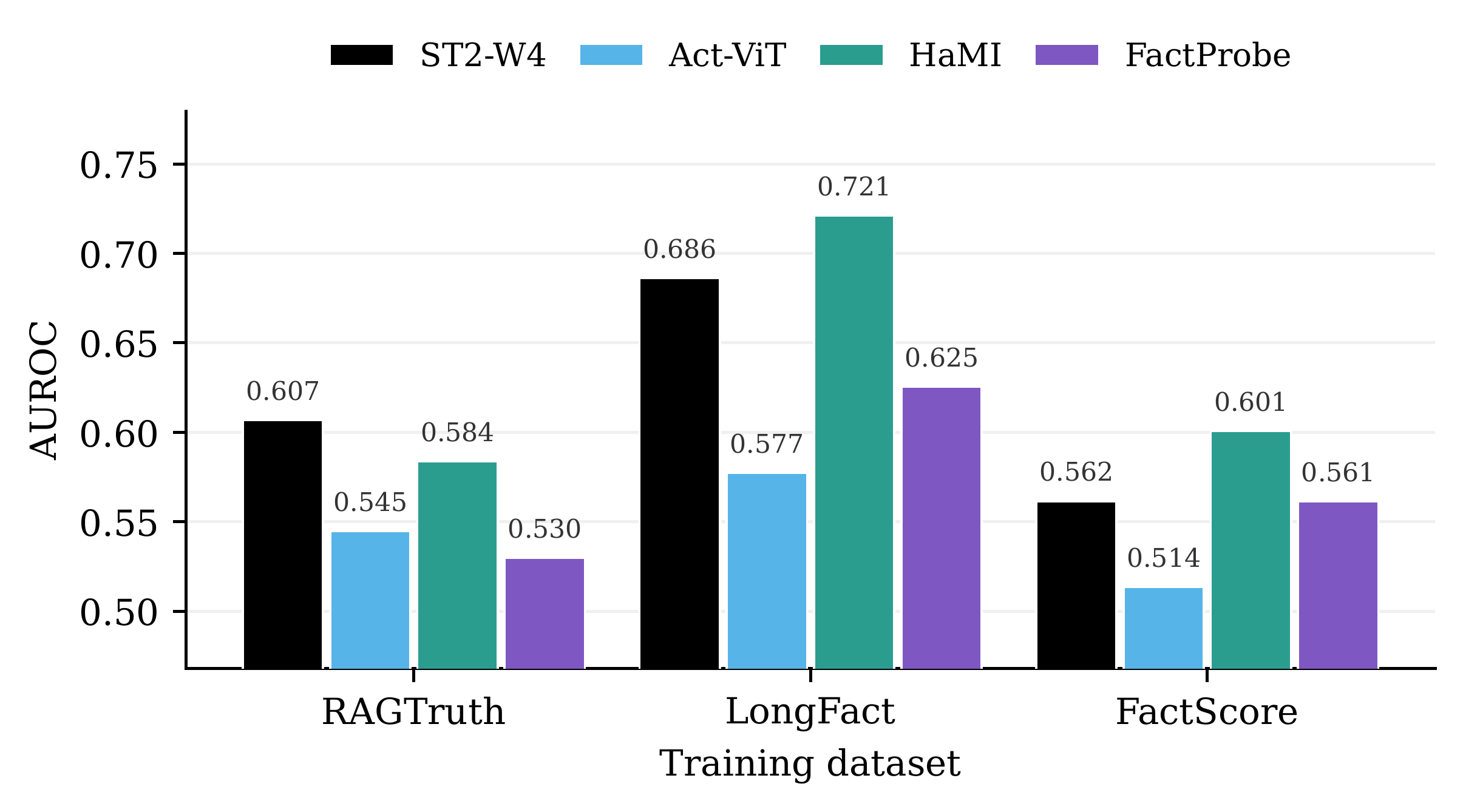}
\caption{\textbf{Held-out transfer by training source.}
The comparison isolates how much the source dataset determines transfer
to unseen long-form factuality settings. Values are aggregated across
all generator models.}
\label{fig:cross_dataset_generalization_mean}
\end{figure}

Figure~\ref{fig:cross_dataset_generalization_mean}
reports held-out AUROC averaged over the two datasets not used for
training. ST2 is $24.6\%$ higher than Act-ViT on average across the
three train-domain choices, with gains from $16.2\%$ to $41.0\%$. It is
close to HaMI on this view, averaging $1.3\%$ higher
overall and differing by less than $4.2\%$ in either direction for each training
source; both methods score individual tokens rather
than one pooled response summary. The transfer pattern supports the same conclusion as
Table~\ref{tab:token_level}: preserving local token evidence is more
robust than collapsing a full response into one activation summary.

\subsection{Calibration of LLM Uncertainty}
\label{sec:results_calibration}

\begin{table}[t]
\centering
\small
\begin{tabular}{lccc}
\toprule
Method & RAGTruth & FactScore & LongFact \\
\midrule
FactProbe  & 0.036 & 0.125 & 0.092 \\
HaMI       & 0.161 & 0.197 & 0.205 \\
Act-ViT    & 0.323 & 0.121 & \textbf{0.041} \\
ST2        & \textbf{0.028} & \textbf{0.081} & 0.088 \\
\bottomrule
\end{tabular}
\caption{\textbf{Aggregate calibration error.}
ECE is averaged over the three generator models for each dataset; lower is better.}
\label{tab:aggregate_ece}
\end{table}

Table~\ref{tab:aggregate_ece} shows that calibration improves most when
local temporal evidence is available throughout the response. ST2 has
the lowest average error overall (0.066), reducing error by $22.1\%$
relative to FactProbe, $59.4\%$ relative to Act-ViT, and $65.0\%$
relative to HaMI. The single exception is LongFact, where Act-ViT attains
a lower ECE than ST2 ($0.041$ vs.\ $0.088$). ST2's LongFact error is
close to its FactScore error ($0.081$), while Act-ViT's low ECE is
specific to this corpus ($0.121$ and $0.323$ on the other two) and
coexists with weaker discrimination than ST2 for all three generators
(AUROC $0.600$--$0.638$ vs.\ $0.681$--$0.721$;
Table~\ref{tab:token_level}). Since a weakly discriminative scorer can
achieve low ECE when its scores concentrate near the base hallucination
rate, we read calibration jointly with discrimination rather than in
isolation.

\subsection{Ablations}
\label{sec:main_ablations}

\paragraph{Performance of ST2 without long-term context.}
Table~\ref{tab:encoder_vs_st2_auroc} compares ST2 with ST2 without its
temporal head. Adding the term head raises the aggregate score
from $0.749$ to $0.790$, a $5.4\%$ relative gain over the ST2 without the temporal head,
and the gain is positive in every aggregate column. The largest
relative improvement is on FactScore ($11.6\%$), which indicates that the temporal head is most useful when
the training data is smaller.

\begin{table}[t]
\centering
\setlength{\tabcolsep}{4pt}
\renewcommand{\arraystretch}{1.05}
\scriptsize
\adjustbox{max width=\linewidth}{%
\begin{tabular}{l cc cc cc}
\toprule
 & \multicolumn{2}{c}{RAGTruth} & \multicolumn{2}{c}{LongFact} &
\multicolumn{2}{c}{FactScore} \\
\cmidrule(lr){2-3} \cmidrule(lr){4-5} \cmidrule(lr){6-7}
Method & AUROC$\uparrow$ & ECE$\downarrow$ & AUROC$\uparrow$ & ECE$\downarrow$ &
AUROC$\uparrow$ & ECE$\downarrow$ \\
\midrule
ST2 & \textbf{0.905} & \textbf{0.028} & \textbf{0.696} & 0.088 & \textbf{0.768} & 0.081 \\
ST2 w/o head & 0.892 & 0.030 & 0.667 & \textbf{0.057} & 0.688 & \textbf{0.079} \\
\bottomrule
\end{tabular}%
}
\caption{\textbf{Temporal-head ablation by dataset.}
Token-level results are grouped by dataset, and each value averages over
the three generator models.}
\label{tab:encoder_vs_st2_auroc}
\end{table}

\begin{figure}[t]
\centering
\includegraphics[width=0.72\linewidth]{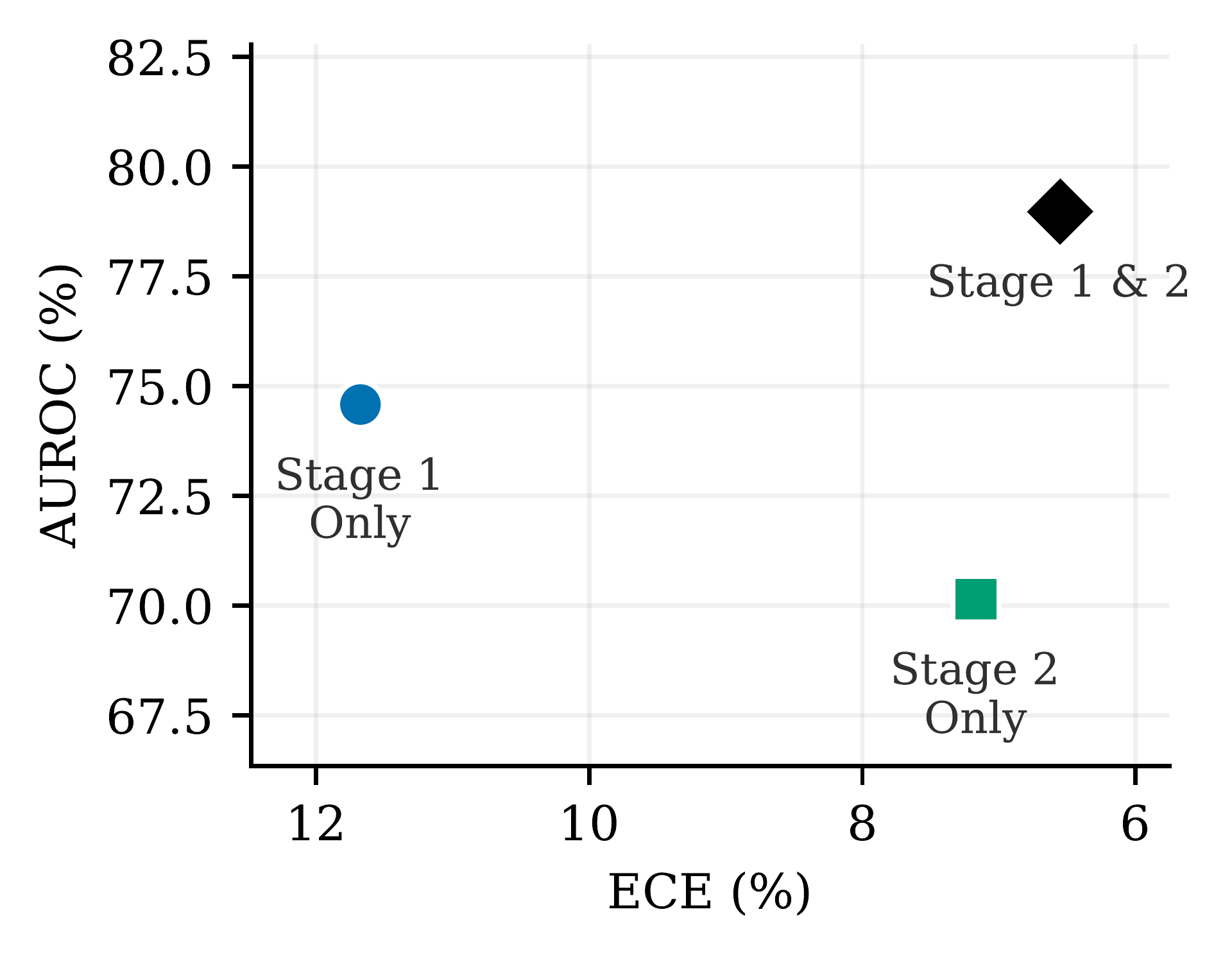}
\caption{\textbf{Stage training trade-offs on all datasets.}
Combining the stages preserves reliable scores while improving hallucination detection.}
\label{fig:token_auroc_ece_tradeoff}
\end{figure}

\paragraph{Effects of each stage}
Figure~\ref{fig:token_auroc_ece_tradeoff} shows that the two training stages play complementary roles.
Stage~1 improves the detection of hallucination signals, yielding stronger discrimination than directly training on the token mask alone. Stage~2 improves the calibration of the predicted hallucination scores. 
Combining both stages achieves the best trade-off, improving discrimination while preserving high calibration.

% Sequence-level hallucination detection and efficiency analysis moved to
% Section~\ref{sec:results}.

\section{Conclusion}

This paper recasts mechanistic hallucination detection as weakly
supervised temporal localization over hidden-state activation windows.
ST2 encodes local layer-token windows with a Vision Transformer,
propagates evidence through a Mamba-2 temporal head, and learns from
isolated-claim training followed by full-response token-mask refinement.
Across RAGTruth, FactScore, and LongFact on three instruction-tuned LLMs,
ST2 obtains strong primary-run AUROC against claim-derived token labels.
Corrected paired tests show the strongest support when dense span labels are available,
which points to annotation quality as the main constraint on broader
localization claims. Two directions follow from these results.
The temporal head's boundary-overfitting calls for noise-robust localization
objectives beyond BCE. Integrating attention-side
features alongside post-residual activations may capture complementary
uncertainty signals that the current representation misses.

\section*{Limitations}

The auxiliary span labels we train and evaluate against are noisy:
claim-level verification pipelines can mis-attribute hallucinated tokens
to neighbouring supported tokens, and the relevant activation signal can
fall outside the span. We therefore
interpret token-level results as localization against claim-derived proxy
labels rather than clean human token annotations. The Stage~2 BCE absorbs
some label noise, but its per-claim results still trail the encoder-only
variant, suggesting the temporal head overfits
span boundaries when the supervision is locally inconsistent. Reproducing
the full pipeline requires matching the released split files, generated
answers, labels, and model identifiers. Finally, we evaluate on English corpora and
instruction-tuned chat models. Generalization to other languages and to
base or reasoning-tuned checkpoints is untested.

\bibliography{references}

% \appendix
% \input{sections/A1_responsible_nlp}
% \input{sections/A2_artifacts}
% \input{sections/A3_experimental_reproducibility}
% \input{sections/A4_additional_results}
% \input{sections/A5_method_details}

\end{document}